\documentclass[12pt,letterpaper]{article}
\usepackage[T1]{fontenc}
\usepackage{tgtermes}
\usepackage[english]{babel}
\usepackage[margin=1in]{geometry}
\usepackage{amsmath,amssymb}

\usepackage{graphicx,needspace}
\usepackage{booktabs,array,tabularx,multirow,makecell,ragged2e}
\usepackage[font=small,labelfont=bf]{caption}
\usepackage[section]{placeins}
\usepackage{microtype}
\usepackage{csquotes}
\usepackage{xurl}
\usepackage[backend=biber,style=apa,natbib=true]{biblatex}
\DeclareLanguageMapping{english}{english-apa}
\usepackage[hidelinks,unicode]{hyperref}

\hypersetup{
  pdftitle={Discovering Sequential Color Encodings for Machine Map Reading through Vision-Language Model Feedback},
  pdfauthor={Chengyun Zhou; Yonghe Sun; Hua Liao; Wenjia Xu; Kaichun Zhou; Mengjie Zhou; Weihua Dong; Zhiwei Wei},
  pdfkeywords={Choropleth maps, cartography, vision-language models, color encoding, GeoAI}
}

\title{\fontsize{16}{19}\selectfont\bfseries
  Discovering Sequential Color Encodings for\\
  Machine Map Reading through Vision-Language Model Feedback}
\author{\parbox{\dimexpr\textwidth-2\tabcolsep\relax}{\centering
  \normalsize Chengyun Zhou\textsuperscript{1,2}, Yonghe Sun\textsuperscript{1,2}, Hua Liao\textsuperscript{1,2}, Wenjia Xu\textsuperscript{3},\\[2pt]
  Kaichun Zhou\textsuperscript{1,2}, Mengjie Zhou\textsuperscript{1,2}, Weihua Dong\textsuperscript{4}, and Zhiwei Wei\textsuperscript{1,2,*}\\[8pt]
  \fontsize{9}{11}\selectfont
  \textsuperscript{1}School of Geographical Sciences, Hunan Normal University, Lushan Road, Changsha, Hunan 410081, China\\[2pt]
  \textsuperscript{2}Hunan Key Laboratory of Geospatial Big Data Mining and Application, Lushan Road, Changsha,~Hunan~410081,~China\\[2pt]
  \textsuperscript{3}School of Information and Communication Engineering, Beijing University of Posts and Telecommunications, Xitucheng~Road,~Beijing~100876,~China\\[2pt]
  \textsuperscript{4}Advanced Interdisciplinary Institute of Satellite Applications, State Key Laboratory of Earth Surface Processes and Resource~Ecology, Faculty of Geographical Science, Beijing Normal University, Xinjiekouwai, Beijing~100875,~China\\[6pt]
  \footnotesize \textbf{*Corresponding author:} Zhiwei Wei, \href{mailto:trentonwei@whu.edu.cn}{\nolinkurl{trentonwei@whu.edu.cn}}}}
\date{}

\begin{document}
\maketitle

\begin{abstract}
Cartographic color design has traditionally been guided by human visual perception, but as machines increasingly become map readers, whether they can guide color design for themselves remains unclear. Moving beyond evaluating predefined encodings, we develop a closed-loop framework using vision-language model (VLM) reading feedback to optimize sequential choropleth palettes. We employ Bayesian optimization guided by four VLMs to refine four-class lightness configurations across three hues with fixed chroma. Final Top-25 palettes outperform initial Top-25 palettes by 7.74--8.01 percentage points (pp), with median lightness spans covering 95.9--97.5\% of feasible ranges and contrast allocation varying across hues and models. On 100 independent maps, learned palettes achieve accuracy differences of $+1.01$, $-1.14$, and $-3.74$ pp relative to ColorBrewer Purples, YlGn, and GnBu, respectively, despite distinct lightness configurations and task-specific performance profiles. These findings demonstrate the potential of machine-reading feedback to discover alternative cartographic color encodings beyond human-oriented designs.
\end{abstract}


\subsection*{Key policy highlights}
\begin{itemize}
\setlength{\itemsep}{0pt}
\item A closed-loop Bayesian framework learns palettes from vision-language model feedback.
\item Optimization raised the mean joint accuracy of the best 25 palettes by 7.74--8.01 pp.
\item Learned palettes had wider lightness spans and different spacing than ColorBrewer.
\item Learned palettes approached ColorBrewer accuracy on independent maps ($\leq 3.74$ pp).
\end{itemize}

\section{Introduction}

Maps are not merely displays of spatial data, but deliberately
constructed visual encoding systems that transform geographic
relationships and thematic attributes into interpretable
representations \citep{slocum2022thematic, wang2025transmi}. Their effectiveness depends on how well visual encodings
support the information needs and reading capabilities of their
intended users \citep{bertin1983semiology,maceachren1995how}.
Among these variables, color is particularly important in thematic
mapping and serves as the principal channel for encoding attribute
values in choropleth maps. For example, research on choropleth color design has established guidelines linking color dimensions to data structure \citep{brewer1994color}, evaluated their effectiveness for value retrieval and spatial-pattern recognition
\citep{brewer1997mapping, liu2018somewhere, szafir2018modeling}, and translated this knowledge into
practical schemes or tools such as ColorBrewer \citep{brewer2003colorbrewer, harrower2003colorbrewer}, MapColorAI \citep{yang2026mapcolorai} and MapMate \citep{tang2026mapmate}. This body of knowledge provides a strong foundation for designing maps for human readers.

However, the growing use of maps by geospatial artificial intelligence systems introduces machines as an additional design audience. Maps and map-like representations are now being increasingly used to support machine spatial memory, navigation, and reasoning \citep{chaplot2020learning, gupta2017cognitive}. For multimodal large
language models (MLLMs), explicitly generating cognitive maps has been shown to improve spatial distance reasoning
\citep{yang2025thinking}. In geographic
information tasks, combining choropleth maps with structured data
can also improve foundation models' (FMs') spatial understanding compared with either representation alone \citep{wei2026maps}. Although these representations serve
different purposes, these studies highlight the value of maps for machine use. As machines become potential map readers, whether cartographic principles developed for human readers also apply to machines, and how maps should be designed to support machine reading, have therefore emerged as new research questions in cartography.

Existing research provides several foundations for addressing these questions and follows two
complementary directions. The first examines machine map understanding through benchmarks and controlled experiments
\citep{dihan2025mapeval,mukhopadhyay2025mapwise,srivastava2025mapiq,
sun2026encoding,sun2026toward}. This direction primarily follows
an \emph{evaluation-and-diagnosis} paradigm: models read supplied maps, and their responses reveal the effectiveness of existing schemes or predefined design alternatives. The second explores AI-assisted map generation and refinement through systems such as MapGPT \citep{zhang2024mapgpt}, CartoAgent \citep{wang2025cartoagent}, MapColorAI \citep{yang2026mapcolorai}, and MapMate \citep{tang2026mapmate}.
Although these systems automate design operations, their choices are largely guided by user intentions and established cartographic knowledge. In both directions, human design knowledge remains the principal basis for specifying or generating candidate encodings, while machine reading outcomes have a limited role
in directing further exploration. These approaches help establish whether tested designs work for machines, but offer less insight into which configurations support machine reading beyond those alternatives. \textbf{To better discover designs suited to machine readers, evaluation needs to become part of the design process, with machines' own reading outcomes driving successive revisions.} Such a feedback loop would enable automated evaluation and refinement of color encodings, while revealing effective color organization for machine use and its relationship to established human-oriented designs.

Motivated by these questions, this study develops a closed-loop framework that uses machine map-reading feedback to iteratively
evaluate and refine choropleth map color encodings for machine readers. First, we construct a controlled choropleth map benchmark in which geographic content, spatial structure, questions, and answer distributions are held
constant, allowing candidate color palettes to be evaluated under directly comparable conditions. Second, we use Bayesian optimization (BO)
to iteratively propose, evaluate, and refine the palettes based on
the map-reading performance of vision-language models (VLMs).
To reduce the color design space explored by BO, we focus on lightness, a key variable in sequential color encoding, and optimize its distribution across thematic classes while keeping hue and chroma constant.
This turns reading outcomes into design feedback, enabling automated exploration of a constrained cartographic color design space.
Third, we examine the lightness patterns of the refined palettes
across hue conditions and model responses, and compare these
palettes with established human-oriented schemes on independent
maps. Beyond producing individual palettes, the study
seeks to identify color organization suited to machine reading and
assess where machine-guided and human-oriented designs yield
similar or different machine-reading performance.

\section{Related work}

\subsection{Cartographic color encoding for humans}

Cartographic color encoding provides a visual means of communicating geographic attributes and their relationships. Early cartographic theories established the expressive roles of visual variables in representing geographic information and further explained how map representations relate to human visual perception and cognitive processes \citep{bertin1983semiology,maceachren1995how}. Building on these theoretical foundations, subsequent research developed systematic guidelines for thematic map color design, clarifying the relationships between color dimensions, data characteristics, and perceptual effectiveness \citep{brewer1994color,brewer2003colorbrewer}. Further studies refined these guidelines by examining color selection, visual discrimination, and the interpretation of geographic attributes across different mapping contexts \citep{harrower2003colorbrewer}. These principles form the theoretical basis for designing color palettes that support accurate attribute identification and comparison.

Building on these theoretical foundations, advances in visual perception research and experimental methods have enabled more systematic investigations into how color configurations affect human map reading. Studies on color discrimination and quantitative interpretation have demonstrated the importance of perceptual differences, lightness, and contextual factors such as visual marks and background colors \citep{schloss2019mapping,szafir2018modeling}. In cartography, controlled experiments have investigated how color dimensions, visual contrast, and classification affect thematic map interpretation and spatial pattern recognition \citep{brewer2002evaluation,dong2016assessing,schiewe2019empirical}. Eye-tracking studies have further evaluated how color schemes and display conditions influence reading accuracy, efficiency, and cognitive load across different users and map-use tasks \citep{dong2014using,qiao2023light}. Beyond readability, computational and user-based assessments have examined the aesthetic quality of map colors in relation to color organization and spatial context \citep{wu2024computational}. Collectively, these studies demonstrate that color effectiveness depends not only on individual color properties but also on their organization, map context, and reading tasks, highlighting the need to evaluate complete color configurations under controlled conditions.

Alongside theoretical and empirical investigations, cartographic research has developed practical methods for color selection and optimization. ColorBrewer translates perceptual and cartographic principles into standardized sequential, diverging, and qualitative palettes, providing reproducible specifications for thematic mapping \citep{harrower2003colorbrewer,brewer2003colorbrewer}.
Subsequent approaches introduced knowledge-based color specification and computational optimization, enabling more flexible color generation based on cartographic rules, learned design patterns, and multiple constraints \citep{christophe2011creative,wu2018adaptive}.

With the development of AI technology, some AI-assisted systems, including MapColorAI \citep{yang2026mapcolorai}, CartoAgent \citep{wang2025cartoagent}, and MapMate \citep{tang2026mapmate}, further support the generation and adjustment of map designs through cartographic knowledge and user-defined requirements. Together, these developments have made cartographic color design increasingly systematic and executable. 

In summary, existing research has established a solid foundation for cartographic color design through theoretical principles, empirical perceptual evaluations, and computational design methods. These advances have clarified how color ordering and visual differences support human map reading and enabled the systematic generation and refinement of color schemes. However, because the underlying design criteria remain primarily human-oriented, their applicability to machine readers and their potential for guiding machine-adaptive color design require further investigation.

\subsection{VLMs for map understanding and AI-driven cartographic design}

Recent advances in VLMs have stimulated the development of benchmarks for systematically evaluating machine map understanding across different geographic tasks. Initial research focused on map content recognition, thematic attribute retrieval, and visual question answering, establishing benchmarks for interpreting information from map images \citep{chang2022mapqa,ung2025cartomapqa,zhang2025mapreader}. Subsequent studies expanded evaluation to more complex spatial relationships, attribute comparisons, navigation, and geographic reasoning \citep{dihan2025mapeval,mukhopadhyay2025mapwise,xing2025can}. More comprehensive benchmarks further incorporated diverse cartographic representations \citep{liu2026can,srivastava2025mapiq}, real-world maps \citep{chen2026omnimapbench,wei2026thinking}, and multi-step reasoning tasks \citep{pyo2026frieda}. Collectively, these studies have established increasingly comprehensive benchmarks for assessing machine map-reading capabilities, providing a foundation for investigating how cartographic representations and visual encodings influence model performance.

Building on these evaluation capabilities, controlled experiments have investigated how cartographic representations and visual encoding choices influence machine spatial reasoning. Comparisons between map-based and structured-data inputs have demonstrated that cartographic representations can contribute to model understanding, particularly when combined with geographic data \citep{wei2026maps}. Further studies have examined the effects of map types and visual encoding design on reasoning performance \citep{sun2026encoding}. For sequential choropleth maps, experimental evidence indicates that color ordering and lightness contrast substantially influence machine reading, whereas hue variations generally have less consistent effects \citep{sun2026toward}. These findings establish the relevance of cartographic design to machine understanding and identify lightness as an important encoding dimension. 

In parallel, advances in large language models have supported increasingly automated cartographic production and design. Autonomous GIS integrates geographic data processing, spatial analysis, and visualization through model-directed workflows \citep{li2023autonomous}, while MapGPT enables map generation and modification through natural-language instructions and cartographic tool use \citep{zhang2024mapgpt}. More specialized systems, including MapColorAI \citep{yang2026mapcolorai}, CartoAgent \citep{wang2025cartoagent}, and MapMate \citep{tang2026mapmate}, extend these capabilities to color generation, map styling, and iterative design refinement. These approaches demonstrate the potential of AI to automate cartographic operations and translate design requirements into practical map representations. Nevertheless, their design decisions are largely guided by user intentions, predefined rules, and established cartographic knowledge, rather than directly optimizing representations according to the reading performance of the models themselves.

In summary, existing research has advanced machine map understanding through benchmark evaluation, identified influential cartographic design factors through controlled experiments, and expanded automated map production through AI-assisted systems. However, machine-reading feedback has not yet been fully integrated into the iterative selection and optimization of cartographic encodings. In particular, it remains unclear how such feedback can guide the optimization of lightness distributions within sequential color palettes and what design patterns emerge from this process. Addressing these questions would extend machine map understanding from evaluating predefined designs toward discovering effective color configurations based on machine-reading performance.

\section{Methodology}
\subsection{Overview of the Framework}

\begin{figure}[htbp]
\centering
\includegraphics[width=\textwidth,height=0.65\textheight,keepaspectratio]{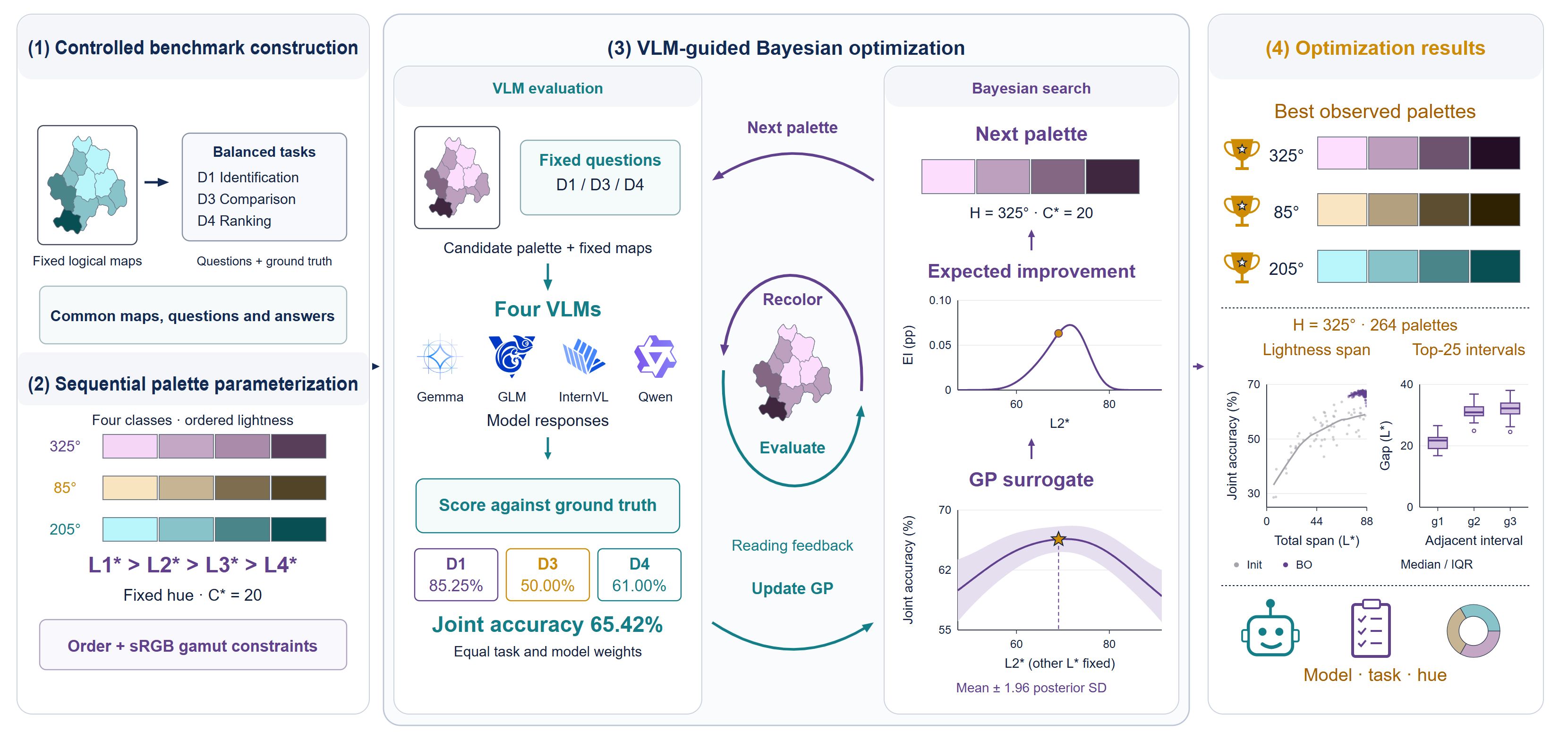}
\caption{Overview of the VLM-guided cartographic color optimization framework. Fixed benchmark maps and reading tasks are used to evaluate candidate palettes through four VLMs. Joint accuracy guides Bayesian optimization of sequential palettes, while the accumulated results support analysis of learned lightness patterns across hues, models, and tasks.}
\label{fig:framework}
\end{figure}

The framework uses VLM map-reading feedback to automatically
evaluate and iteratively refine sequential choropleth map color palettes for machine
readers. Through this process, we further examine the lightness patterns emerging from optimization and compare the resulting palettes with established human-oriented color schemes. To achieve this, the framework comprises four components (Figure~\ref{fig:framework}):

(1) \textbf{Controlled benchmark construction}
(\textit{Section~\ref{sec:benchmarkConstruction}}).
This component establishes fixed logical maps and balanced
map-reading tasks, providing the common map content and questions
used to evaluate every candidate color palette.

(2) \textbf{Sequential palette parameterization}
(\textit{Section~\ref{sec:sequentialPalette}}).
With the benchmark content fixed, this component defines how its
thematic classes can be colored. To keep the search space manageable, four-class palettes are represented by ordered lightness values under fixed hue and chroma conditions. Sequential and gamut constraints delimit the configurations available for
optimization.

(3) \textbf{VLM-guided Bayesian optimization}
(\textit{Section~\ref{sec:bayOptimization}}).
This component links the parameterized color palettes to benchmark
evaluation. Candidate palettes are applied to the fixed benchmark maps,
and responses from four VLMs are scored against ground truth.
Their joint accuracy updates a Gaussian process surrogate used to select subsequent candidates, allowing reading feedback to guide successive palette proposals.

(4) \textbf{Optimization results}
(\textit{Section~\ref{sec:results}}).
This component summarizes palette performance during
feedback-guided search, learned palette lightness encoding
patterns across hue conditions and VLMs, and comparisons with
human-oriented schemes on independent validation maps.

\subsection{Controlled benchmark construction}
\label{sec:benchmarkConstruction}
We constructed a controlled choropleth benchmark with fixed geographic content and reading tasks to obtain comparable machine-reading feedback for palette optimization. Benchmark construction comprised logical map generation, task design, and controlled map rendering. 

\subsubsection{Logical map generation}
\label{sec:logical_maps}
Logical maps define regional geometries and thematic classes independently of the color palette, providing fixed content for later color palette evaluation. We constructed 100 logical maps through geometry sampling, thematic attribute assignment, and quality control.

\textbf{(1) Geometry sampling.} To provide varied adjacency relationships with manageable visual complexity, we randomly selected windows containing 24--40 US county-level regions \parencite{sun2026toward}. Local sampling was used to reduce reliance on familiar geographic outlines. County names were replaced with randomly generated two-letter English identifiers, unique within each map, to further limit the use of prior geographic knowledge.

\textbf{(2) Thematic attribute assignment.} Attribute distributions were drawn from thematic variables in MapQA \parencite{chang2022mapqa} and assigned to the sampled regions following the spatial-pattern design of \citet{wei2026maps}. The benchmark included cluster, trend, structure, and random patterns, with 25 maps each, to cover different spatial arrangements. Values were classified into four thematic classes, an established choice in sequential choropleth mapping that provides three adjacent lightness intervals for examining contrast allocation within a manageable search space.

\textbf{(3) Quality control.} Invalid geometries and clipping fragments were removed to prevent rendering errors. To limit difficulties caused by small or elongated regions, retained polygons were required to have a compactness of at least 0.18, an area of at least 0.30 times the mean and 0.25 times the median regional area, and a bounding-box aspect ratio no greater than 4.5. Subsets failing these criteria or the region-count requirement were discarded and resampled.

\subsubsection{Task design}
\label{sec:taskDesign}

To evaluate how candidate color palettes support machine map reading, we paired each logical map with five multiple-choice questions based on established cartographic task classifications and previous map-reading research
\citep{roth2013taxonomy,wei2026maps}. The questions covered attribute identification, spatial recognition, attribute comparison, ranking, and spatial-pattern delineation, with one question per dimension (Table~\ref{tab:benchmark_tasks}). Question types were balanced across the benchmark: the two D1 types and the highest- and lowest-class questions in D4 were equally represented, while D3 questions were distributed as evenly as possible among same-class, adjacent-class, and nonadjacent-class comparisons. 

\begin{table}[htbp]
\centering
\small
\caption{Map-reading tasks and question types included in the benchmark.}
\label{tab:benchmark_tasks}
\setlength{\tabcolsep}{4pt}
\begin{tabularx}{\textwidth}{@{}l >{\raggedright\arraybackslash}p{2.6cm} >{\raggedright\arraybackslash}p{2.9cm} >{\RaggedRight\arraybackslash}X@{}}
\toprule
\textbf{Dimension} & \textbf{Task} & \textbf{Question type} & \textbf{Description and experimental role} \\
\midrule

D1 &
Attribute identification &
Class-to-region; region-to-class &
Identifies the region corresponding to a specified thematic class or determines the class assigned to a specified region. \\
\addlinespace[3pt]
D2 &
Spatial recognition &
Direction; adjacency &
Determines the directional or adjacency relationship between two regions. \\
\addlinespace[3pt]
D3 &
Attribute comparison &
Higher; lower; equal &
Compares the thematic classes of two specified regions. Equality refers to membership in the same thematic class rather than equality of the underlying raw values. \\
\addlinespace[3pt]
D4 &
Ranking &
Highest; lowest &
Identifies a region assigned to the highest or lowest thematic class among the provided candidates. Local and global ranking are not treated as separate task types. \\
\addlinespace[3pt]
D5 &
Pattern delineation &
Cluster; trend; structure &
Recognizes the global spatial organization of the thematic classes. \\

\bottomrule
\end{tabularx}
\end{table}

\subsubsection{Controlled map rendering}
\label{sec:mapRendering}

To control non-color influences on model performance, logical maps were rendered automatically using GeoPandas and Matplotlib with a common layout. The map body was centered, with polygon boundaries delineating regions and their two-letter identifiers placed at the centroids. A title appeared above the map, a legend below it, and a north arrow in the upper-right corner. Each candidate palette supplied the four thematic class colors (defined in \textit{Section~\ref{sec:sequentialPalette}}) for the map fills and corresponding legend swatches. For each
logical map, geometry, class assignments, label content, and layout remained fixed across evaluations. Maps were exported at \(1200\times1200\) pixels and approximately 220~DPI.

\subsection{Sequential palette parameterization} 
\label{sec:sequentialPalette}
With map content fixed in \textit{Section~\ref{sec:benchmarkConstruction}},
we next defined the color palette parameters to be optimized using VLM
map-reading feedback. Lightness is a primary variable for conveying
order in sequential choropleth maps
\citep{brewer2003colorbrewer,slocum2022thematic}. Previous
machine-reading experiments also show the importance of sequential
ordering and sufficient lightness contrast, while hue effects are
smaller and less consistent \citep{sun2026toward}. We therefore
focused on the distribution of lightness across the four thematic
classes, holding hue and chroma fixed for each optimization run.
This also reduced an unrestricted twelve-parameter color design
space to four lightness variables, keeping the search manageable
given the cost of repeated VLM evaluations. To preserve sequential
encoding and provide consistently
scaled optimization inputs, we define an \textbf{ordered lightness
representation}, determine \textbf{feasible lightness ranges},
and apply \textbf{parameter normalization}.

(1) \textbf{Ordered lightness representation}. 
We used CIELCh(ab) to represent colors, because it separates lightness $L^*$ from chroma $C^*$ and hue $H$, allowing lightness to vary while the chromatic coordinates remain fixed \citep{cie2018colorimetry}. Each four-class color palette is defined as
\begin{equation}
    \boldsymbol{\theta}=(L_1^*,L_2^*,L_3^*,L_4^*).
\end{equation}
\(H\) and \(C^*\) were controlled within each search to focus on lightness organization. To preserve sequential encoding \parencite{brewer2003colorbrewer,slocum2022thematic}, we imposed $L_1^*>L_2^*>L_3^*>L_4^*$, with the correspondence between class indices and colors fixed throughout optimization and evaluation.

\textbf{(2) Feasible lightness ranges.}
Because candidate palettes are evaluated through map images presented to the VLMs, their CIELCh(ab) specifications are converted to sRGB for rendering. Some CIELCh(ab) colors, however, fall outside the sRGB gamut. We therefore determined a feasible lightness range for each fixed hue--chroma condition to avoid channel clipping that would alter the intended colors \parencite{iec1999srgb}. Colors were first converted to CIELAB using
\begin{equation}
    a^* = C^*\cos\left(\frac{\pi H}{180}\right),
    \qquad
    b^* = C^*\sin\left(\frac{\pi H}{180}\right),
\end{equation}
and then to linear sRGB under the D65 illuminant and $2^\circ$ standard observer. A color was accepted only when all three linear RGB channels lay within $[0,1]$.

The lower and upper lightness boundaries were located by binary search and rounded inward to conservative integer limits, denoted by $[L_{\min}^*,L_{\max}^*]$. All four class lightness values were restricted to this range. Palettes containing identical colors after 8-bit sRGB quantization were rejected, and duplicate palettes with the same ordered RGB values were evaluated only once. The hue--chroma settings and corresponding lightness limits are reported in \textit{Section~\ref{sec:experSetup}}.

\textbf{(3) Parameter normalization.}
Absolute lightness values were used for rendering. To provide consistently scaled inputs for subsequent optimization in \textit{Section~\ref{sec:bayOptimization}} across hue conditions, class lightness values were normalized by their corresponding feasible ranges:
\begin{equation}
    \widetilde{L}_i
    =
    \frac{L_i^*-L_{\min}^*}
         {L_{\max}^*-L_{\min}^*},
    \qquad i=1,\ldots,4.
\end{equation}

\subsection{VLM-guided Bayesian optimization}
\label{sec:bayOptimization}

In this section, we evaluated candidate palettes from the design space defined in
\textit{Section~\ref{sec:sequentialPalette}} on the fixed benchmark in
\textit{Section~\ref{sec:benchmarkConstruction}}, using VLM map-reading
accuracy to guide iterative palette refinement. Because the relationship between palette parameters and reading
accuracy is unknown, and each evaluation requires map rendering
and model inference, we adopted BO. BO uses predicted performance and uncertainty to balance the
refinement of promising palettes with exploration of less-tested
configurations, making efficient use of costly evaluations
\citep{shahriari2016taking}.
Following the standard
BO workflow, the procedure comprises objective definition, initial sampling, surrogate modeling, candidate acquisition, and iterative updating.

\subsubsection{Objective definition}
\label{sec:boObjective}
To turn machine reading outcomes into palette-level design feedback, each candidate was evaluated by the same $M$ VLMs on
$N=100$ fixed benchmark maps. Their accuracies were averaged to
reduce dependence on any single model's responses. The evaluated
models are specified in \textit{Section~\ref{sec:experSetup}}. Model answers were scored against ground truth, so palette quality was measured by task accuracy rather than subjective ratings. The objective was to maximize joint accuracy over the target
tasks $\mathcal{D}=\{\mathrm{D1},\mathrm{D3},\mathrm{D4}\}$:
\begin{equation}
    J(\boldsymbol{\theta})
    =
    \frac{1}{MN|\mathcal{D}|}
    \sum_{m=1}^{M}
    \sum_{n=1}^{100}
    \sum_{d\in\mathcal{D}}
    z_{m,d,n}(\boldsymbol{\theta}),
    \qquad
\end{equation}
where $m$, $n$, and $d$ denote the model, map, and task, respectively, and $z_{m,d,n}$ equals 1 for a correct answer and 0 otherwise. Missing or invalid answers were counted as incorrect. Models and target tasks received equal weight.
The target tasks (D1, D3, and D4) were selected because they require decoding the correspondence between colors and thematic classes. D2 was retained as a spatial-relation control, while D5 was recorded as a diagnostic task because its low and unstable preliminary performance provided a weak optimization signal. Neither entered the objective.

To estimate uncertainty associated with the finite map sample, we used map-block bootstrap resampling \parencite{efron1993bootstrap}. Each sampled map retained its responses across all models and target tasks, preserving within-map dependence. For each palette, the evaluation returned its joint accuracy $y_j=J(\boldsymbol{\theta}_j)$ and bootstrap variance $v_j$. These variances were used in surrogate fitting to account for
uncertainty associated with the finite benchmark (\textit{Section~\ref{sec:boSurrogate}}).

\subsubsection{Initial sampling}
\label{sec:boInitialization}
To provide initial observations covering different lightness configurations, we constructed 64 palettes for each hue condition: 32 obtained directly by scrambled Sobol sampling and 32 selected to supplement interval diversity. Sobol sampling was used for its low-discrepancy coverage of the unit parameter space \parencite{owen1997scrambled}.

For the first 32 palettes, four-dimensional points were drawn sequentially from a scrambled Sobol sequence in $[0,1]^4$. For each point, the four coordinates were sorted into descending order, denoted by $u_{(1)} \geq \cdots \geq u_{(4)}$, and mapped to the feasible lightness range:
\begin{equation}
    L_i^*
    =
    L_{\min}^*
    +
    u_{(i)}(L_{\max}^*-L_{\min}^*),
    \qquad i=1,\ldots,4.
\end{equation}
Candidates were checked against the ordering, gamut, and color-uniqueness requirements in \textit{Section~\ref{sec:sequentialPalette}}. 

To obtain the remaining 32 palettes, we generated an independent pool of $2^{12}=4,096$ scrambled Sobol points and applied the same sorting, mapping, and validity checks. Duplicates within the pool and palettes already retained in the first set were excluded. Greedy maximin selection was then used to identify candidates that added coverage beyond the first 32 palettes \parencite{gonzalez1985clustering}. The selection distance considered both normalized class lightness values and adjacent intervals, so that the additional palettes varied in where their colors lay along the lightness
range and how contrast was distributed between neighboring
classes. The latter was represented by three normalized intervals:
\begin{equation}
    \widetilde{g}_i
    =
    \widetilde{L}_i-\widetilde{L}_{i+1}
    =
    \frac{L_i^*-L_{i+1}^*}
         {L_{\max}^*-L_{\min}^*},
    \qquad i=1,2,3.
\end{equation}
Differences in the four normalized lightness values and the three normalized intervals received equal weight as two feature groups. Starting with the first 32 palettes, each selection step added the candidate whose minimum distance to the current selected set was greatest. This continued until 32 additional palettes had been selected.

The resulting 64 palettes were then evaluated using the procedure in Section~\ref{sec:boObjective}, yielding the initial history
$\mathcal{H}_0=\{(\boldsymbol{\theta}_j,y_j,v_j)\}_{j=1}^{64}$
for surrogate fitting.

\subsubsection{Gaussian process surrogate modeling}
\label{sec:boSurrogate}

In our BO procedure, a Gaussian process (GP) estimated candidate scores before costly VLM evaluation \parencite{rasmussen2006gaussian}. Its kernel measures similarity between palettes, allowing observed scores to inform predictions for similar, unevaluated configurations. 

For sequential choropleth maps, palette similarity can reflect both the lightness of individual classes and the contrast between neighboring classes. The former describes where class colors lie along the lightness range; the latter describes how contrast is allocated across the sequence. We therefore considered an absolute-lightness kernel $k_L$ and an interval kernel $k_G$, using the normalized parameters defined in
\textit{Sections~\ref{sec:sequentialPalette} and \ref{sec:boInitialization}}. Both kernels used Matérn-$3/2$ covariance functions to allow
moderately smooth variation in palette performance, with
automatic relevance determination (ARD) assigning a separate
length scale to each input dimension
\citep{seeger2004gaussian}. Their combination was

\begin{equation}
    k_{\mathrm{comb}}(\mathbf{x},\mathbf{x}')
    =
    \sigma_f^2
    \left[
        (1-\rho)
        k_L(\widetilde{\mathbf{L}},
            \widetilde{\mathbf{L}}')
        +
        \rho
        k_G(\widetilde{\mathbf{g}},
            \widetilde{\mathbf{g}}')
    \right],
\end{equation}
where $\widetilde{\mathbf{L}}=(\widetilde{L}_1,\ldots,\widetilde{L}_4)$,
$\widetilde{\mathbf{g}}=(\widetilde{g}_1,\widetilde{g}_2,\widetilde{g}_3)$,
and $\mathbf{x}=(\widetilde{\mathbf{L}},\widetilde{\mathbf{g}})$.
The signal variance $\sigma_f^2$ controls the overall covariance scale, while $\rho\in[0,1]$ weights the two components. The interval kernel links palettes with similar contrast allocations even when their absolute lightness positions differ. Since intervals are derived from the four lightness values, they introduce no additional optimization variables.

To determine whether interval information improved prediction, we compared an absolute-lightness GP, with kernel $\sigma_f^2 k_L$, against the combined-kernel GP using the 64 initial observations for each hue. Selection used five repetitions of five-fold outer cross-validation, with five-fold inner cross-validation for hyperparameter selection based on predictive negative log-likelihood (NLL) \parencite{varma2006bias}. Within each training fold, scores were standardized by their mean and standard deviation, and bootstrap variances were rescaled accordingly and supplied as observation-noise variances. Held-out observations were used only to assess predictions. The combined kernel was selected if its mean outer-fold NLL was at least 0.01 lower than that of the absolute-lightness GP; otherwise, the simpler model was retained. After selection, the GP was fitted to all available observations. Kernel type remained fixed throughout the search, while score-standardization statistics and continuous hyperparameters were updated after each batch. ARD length scales were constrained to $[0.05,10]$, signal variance to $[0.1,5]$, and $\rho$ to $[0,1]$. The updated posterior predictions were passed to the acquisition procedure described next.

\subsubsection{Candidate acquisition}
\label{sec:boAcquisition}

To select the next palettes for evaluation, we generated a fresh
pool of 4,096 scrambled Sobol candidates across the feasible
space, following the transformation and validity checks in \textit{Section~\ref{sec:boInitialization}}. Duplicate and previously
evaluated palettes were excluded. Candidates were prioritized by expected improvement (EI),
which balances predicted performance with uncertainty, allowing
less-explored configurations with potential for improvement to
be selected and reducing the risk of premature concentration
on a local region \citep{jones1998efficient,shahriari2016taking}:
\begin{equation}
    \operatorname{EI}_t(\boldsymbol{\theta})
    =
    \mathbb{E}\!\left[
        \max\!\left(f(\boldsymbol{\theta})-f_t^{+},0\right)
        \,\middle|\,\mathcal{H}_t
    \right],
\end{equation}
where $f(\boldsymbol{\theta})$ is the latent score modeled by
the GP, $\mathcal{H}_t$ is the accumulated evaluation history,
and $f_t^{+}$ is the highest posterior mean among evaluated
palettes. This surrogate-based reference accounts for evaluation
uncertainty rather than relying directly on the highest observed
score. EI was estimated using 512 posterior samples per candidate,
with predictions and the reference expressed on the same
standardized scale.

\subsubsection{Iterative updating}
\label{sec:boUpdating}

The selected palettes were rendered and evaluated on the fixed benchmark, and their observed scores and bootstrap variances were added to the history. The GP was then refitted using all accumulated observations before selecting the next batch. This evaluation--update--selection cycle continued until the predefined number (\textit{Section~\ref{sec:experSetup}}) of candidate palettes had been evaluated.

\subsection{Experimental settings}
\label{sec:experSetup}

\textbf{(1) Evaluated models.} To obtain design feedback from different machine readers, we
used four locally deployed VLMs from different model families: InternVL3.5-8B (InternVL), GLM-4.6V-Flash (GLM), Qwen3.5-9B (Qwen), and Gemma-4-12B-IT (Gemma). All four models read the same maps and answered the same questions, with pretrained weights held fixed throughout the experiment. Their performance jointly guided palette selection, while model-level scores were retained for the cross-model analysis.

\textbf{(2) Evaluation process.} Each model received a rendered map together with its five multiple-choice questions, using the same Chinese prompting template across palette conditions. All experiments ran locally on two NVIDIA RTX 4090 GPUs with 24 GB of memory each. InternVL, GLM, and Qwen used 4-bit quantization, while Gemma used 8-bit quantization. Responses were generated with deterministic decoding, automatically parsed, and matched against the ground-truth answers. The same pipeline was used throughout search and independent validation.

\textbf{{(3) Search configuration.}} To examine whether learned lightness patterns recurred across chromatic conditions, we conducted separate joint searches at $H=325^\circ$, $85^\circ$, and $205^\circ$, evenly spaced around the hue circle. Chroma was fixed at $C^*=20$ to retain visible color while allowing broad displayable lightness ranges. Following the procedure in \textit{Section~\ref{sec:sequentialPalette}}, the feasible ranges were $[4,92]$, $[14,93]$, and $[29,94]$, respectively. Each search used the same 100 logical maps and began with 64 initial palettes, followed by 200 BO palettes evaluated in 100 batches of two candidates, yielding 264 evaluated palettes per hue. The four-model joint objective guided candidate selection throughout. The optimization results and comparisons of learned lightness patterns across hues and models are presented in \textit{Section~\ref{sec:results}}.

\textbf{(4) Independent validation.}
To test the learned palettes on new maps and compare them
with established human-oriented schemes, we conducted an
independent validation using 100 new logical maps from France and Switzerland (50 maps per country). These maps followed the same task design and rendering procedures in
\textit{Section~\ref{sec:benchmarkConstruction}}.

For each hue, we selected the 25 highest-scoring palettes by joint accuracy on the search benchmark from all 264 evaluated candidates and fixed these final joint Top-25 sets before validation. The Top-25 sets at $325^\circ$, $85^\circ$, and $205^\circ$ were compared with four-class ColorBrewer Purples, YlGn, and GnBu, respectively, chosen for their broadly corresponding hues rather than exact hue and chroma matching \citep{harrower2003colorbrewer}. Each selected palette and reference scheme was applied to all 100 validation maps and evaluated by the same four VLMs using identical questions and evaluation procedures. Joint, task-specific, and model-specific accuracies were compared in \textit{Section~\ref{sec:humanCompare}}.

\textbf{(5) Lightness structural measures.}

To characterize the lightness patterns learned through VLM feedback, we examined the total lightness span, its allocation across adjacent intervals, and the positions of the four class colors. These measures distinguish overall contrast from its distribution within a palette.

The total lightness span and its normalized value were
defined as
\begin{equation}
    R_L = L_1^*-L_4^*,
    \qquad
    \widetilde{R}_L =
    \frac{R_L}{L_{\max}^*-L_{\min}^*}.
\end{equation}
Here, $R_L$ measures the separation between the lightest
and darkest classes, while $\widetilde{R}_L$ expresses
the proportion of the feasible lightness range occupied
by the palette, allowing comparison across hue conditions.

Contrast allocation was described by the three adjacent
lightness intervals and their proportions of the total span:
\begin{equation}
    g_i = L_i^*-L_{i+1}^*,
    \qquad
    p_i = \frac{g_i}{R_L},
    \qquad i=1,2,3.
\end{equation}
The proportions satisfy $p_1+p_2+p_3=1$ and describe
how contrast is distributed from the lightest to the
darkest class. Unlike $\widetilde{g}_i$ in
Section~\ref{sec:boInitialization}, which is normalized
by the feasible range, $p_i$ is normalized by the
palette's own span.

The four-class lightness profile of a palette was represented by
$(L_1^*,L_2^*,L_3^*,L_4^*)$. We used the normalized class positions
$\widetilde{L}_i$ defined in
\textit{Section~\ref{sec:sequentialPalette}} to describe where each class lay within its available lightness range.

\section{Results}
\label{sec:results}

\subsection{Palette performance during feedback-guided search}
\label{sec:optiBehavior}

\begin{figure}[htbp]
\centering
\includegraphics[width=\textwidth,height=0.65\textheight,keepaspectratio]{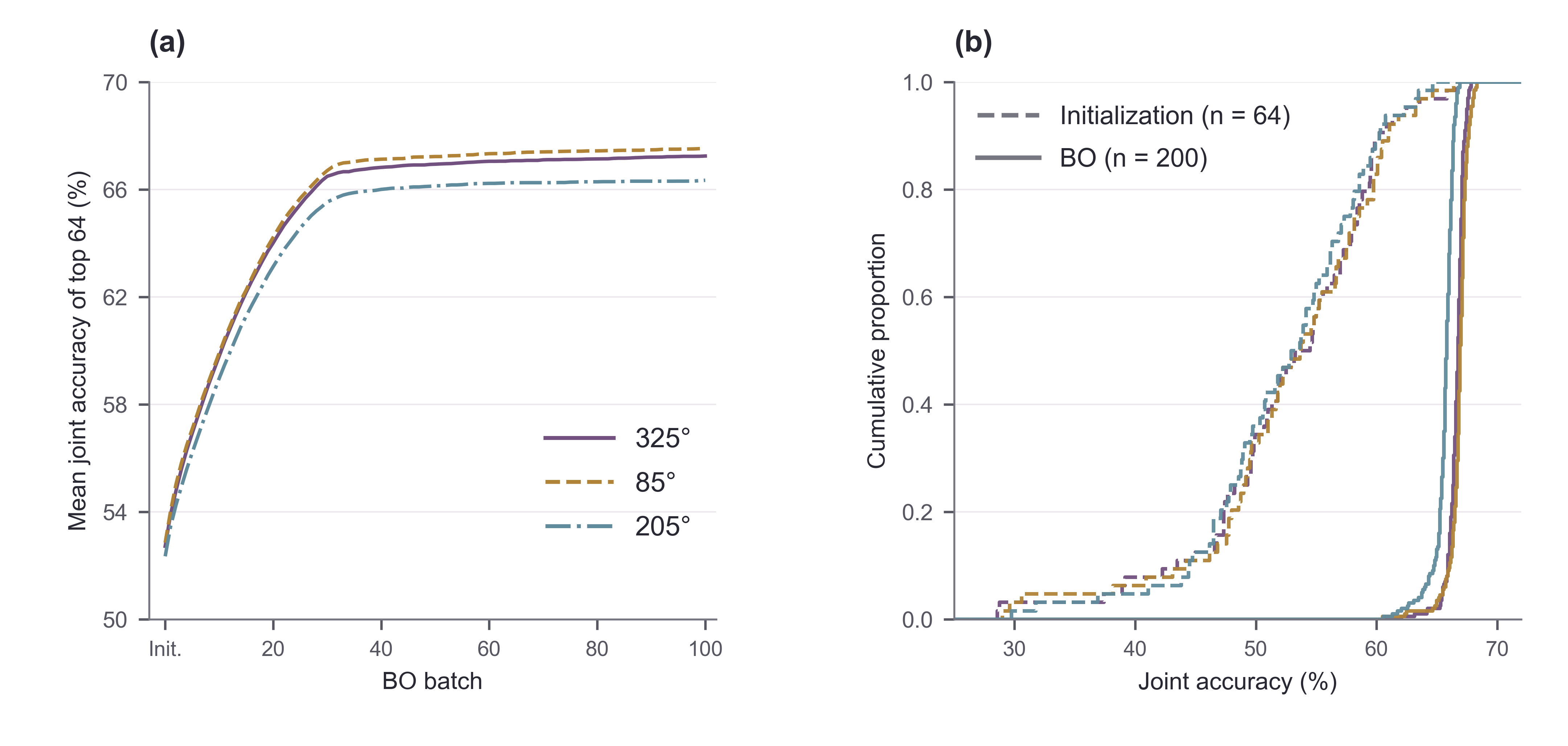}
\caption{Palette performance during feedback-guided search across three hue conditions. Each search evaluated 64 initial and 200 BO palettes on the same 100 maps. (a) Mean joint accuracy of the 64 highest-scoring palettes evaluated up to each BO batch, starting with the 64 initial palettes at batch 0. (b) Empirical cumulative distributions of joint accuracy for initial (dashed) and BO (solid) palettes. Colors identify hue conditions. Joint accuracy averages D1, D3, and D4 across four VLMs.}
\label{fig:optiPerformance}
\end{figure}

To assess the effectiveness of feedback-guided optimization, we examined changes in palette accuracy during search and compared the accuracy distributions of initial and BO candidates (Figure~\ref{fig:optiPerformance}). All palettes were evaluated on the same 100 maps that were generated in \textit{Section~\ref{sec:benchmarkConstruction}} using identical questions and fixed model weights.

\textbf{(1) Changes in accuracy during search.}
Figure~\ref{fig:optiPerformance}(a) shows the mean joint accuracy of the 64 highest-scoring palettes among all candidates evaluated up to each BO batch, starting with the 64 initial palettes. At $H=325^\circ$, $85^\circ$, and $205^\circ$, the means increased from 52.72\%, 52.85\%, and 52.34\% at initialization to 64.01\%, 64.22\%, and 63.13\% by batch 20, and further reached 67.24\%, 67.52\%, and 66.34\% by batch 100. These correspond to overall improvements of 14.00--14.68~pp across the three hue conditions. Most gains occurred during the early search batches, followed by progressively smaller improvements, indicating that the search rapidly identified high-performing palettes and continued to improve the top-performing candidate set.

\textbf{(2) Distribution of candidate accuracy.}
To examine whether the improvement extended beyond a few top-performing palettes, we compared all 64 initial and 200 BO candidates (Figure~\ref{fig:optiPerformance}(b)). Across the three hues, mean joint accuracy increased from 52.34--52.85\% for the initial palettes to 65.63--66.84\% for the BO candidates, corresponding to improvements of 13.29--13.99~pp. Meanwhile, between-palette standard deviations decreased from 7.03--7.82~pp to 0.71--0.93~pp. These results show that BO consistently proposed palettes with higher and more concentrated accuracy, rather than identifying only a few isolated high-performing candidates.

Together, these findings demonstrate that VLM reading feedback can effectively guide Bayesian optimization toward multiple high-performing palettes under controlled evaluation conditions. 

\subsection{Learned palette lightness encoding patterns}
\label{sec:learnedLightness}

Having established the effectiveness of feedback-guided search, we further examined the lightness patterns associated with higher reading accuracy. At $(H,C^*)=(325^\circ,20)$, we compared the 64 initial and 200 BO palettes and characterized the final Top-25 set in terms of total lightness span, adjacent-interval allocation, and four-class profiles.

\begin{figure}[htbp]
    \centering
    \includegraphics[width=\textwidth,height=0.65\textheight,keepaspectratio]{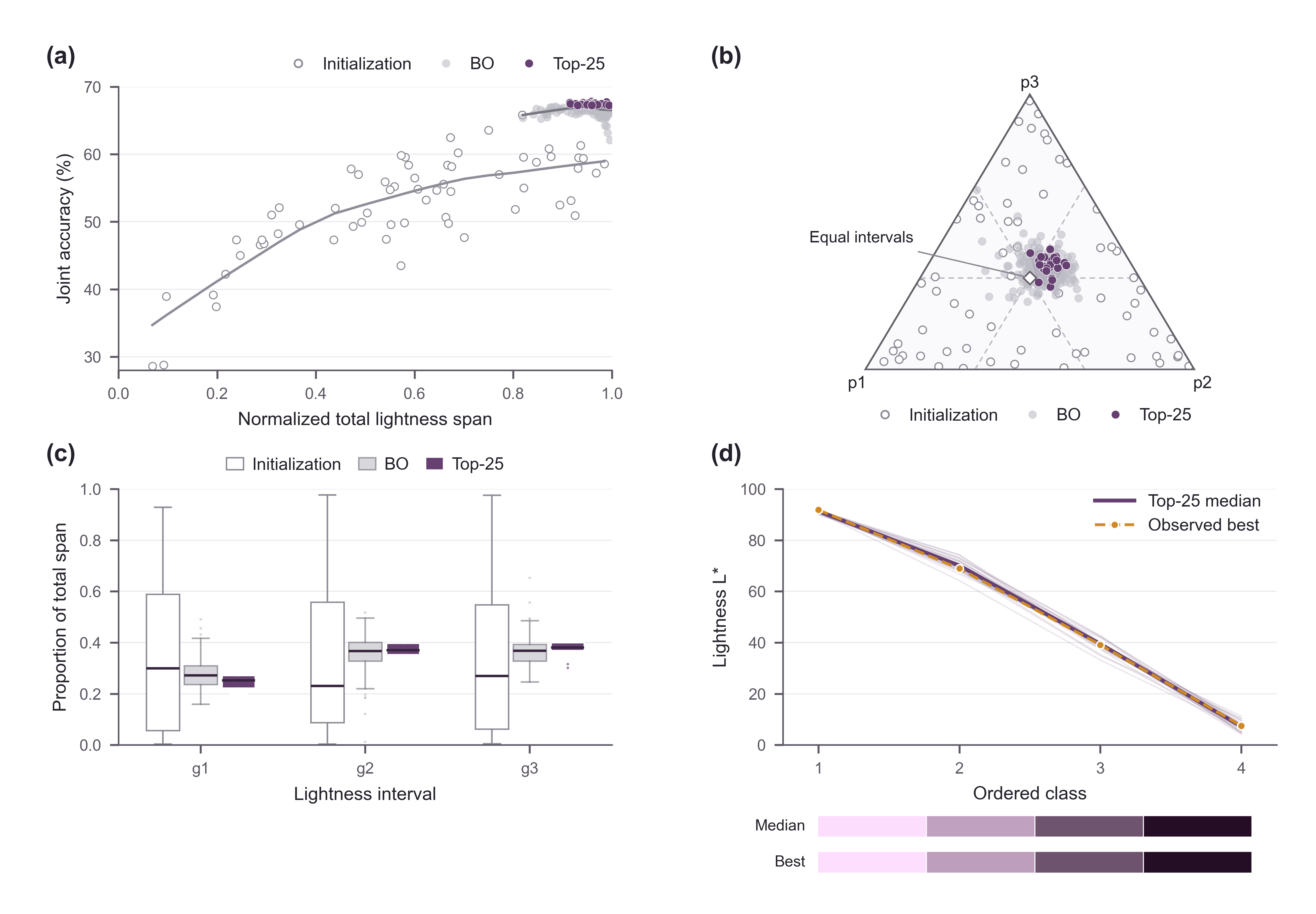}
    \caption{Learned lightness patterns at $H=325^\circ$ and $C^*=20$. The final Top-25 set, selected by joint accuracy, is highlighted throughout. (a) Relationship between total lightness span and joint accuracy across evaluated palettes. (b) Adjacent-interval proportions of the Top-25 palettes within the initial and BO distributions. (c) Interval-proportion distributions across initial, BO, and Top-25 palettes. (d) Lightness profiles of the Top-25 palettes, their class-wise median, and the best-observed palette. Color strips illustrate the median and best-observed palettes.}
    \label{fig:learned_lightness_patterns}
\end{figure}

\textbf{(1) Total lightness span.}
Joint accuracy generally increased with total lightness span (Figure~\ref{fig:learned_lightness_patterns}(a)). While the initial palettes covered a wide range of spans and accuracies, BO palettes concentrated near the upper limit of the feasible range with higher accuracy. The Top-25 palettes had a median span of 84.35 (5th--95th percentile: 80.75--87.02), occupying 95.9\% of the maximum feasible span. These results indicate that high-performing palettes favored broad lightness coverage. 

\textbf{(2) Contrast allocation between adjacent classes.}
The distribution of lightness contrast became more concentrated during optimization (Figure~\ref{fig:learned_lightness_patterns}(b,c)). Compared with the widely varying initial palettes, BO palettes favored a smaller first interval and larger middle and final intervals. The Top-25 set had mean interval proportions of $(p_1,p_2,p_3)=(0.251,0.370,0.379)$ (Table~\ref{tab:hueLightness}). Thus, approximately one-quarter of the total contrast was allocated between the two lightest classes, while the remaining contrast was distributed more evenly between the other two class pairs. The overlapping distributions of the middle and final intervals indicate that effective palettes shared this general allocation pattern without requiring identical internal spacing.

\textbf{(3) Four-class lightness profiles.}
The complete lightness profiles further illustrated these patterns (Figure~\ref{fig:learned_lightness_patterns}(d)).
The Top-25 median profile was $(91.38, 70.07, 39.39, 7.24)$, closely resembling the best-observed profile of $(91.84, 68.93, 39.11, 7.47)$.
The best-observed palette achieved a joint accuracy of 67.83\%.
Together, these profiles show that high-performing palettes combined near-maximal lightness coverage with unequal contrast allocation, particularly a relatively compressed interval between the two lightest classes.

\subsection{Consistency across hues and VLMs}
\label{sec:robustnessAnalysis}

To examine the consistency of the lightness encoding patterns identified in \textit{Section~\ref{sec:learnedLightness}}, we compared the total lightness span, contrast allocation, and four-class profiles of high-performing palettes across hue conditions and VLMs.

\subsubsection{Consistency across hue conditions}
\label{sec:hueTransfer}

We compared the final joint Top-25 sets independently optimized at $H=325^\circ$, $85^\circ$, and $205^\circ$, using normalized lightness measures to account for their different feasible ranges (Table~\ref{tab:hueLightness}).

\textbf{(1) Total lightness span.}
Broad lightness coverage was consistent across all three hues. The median normalized spans were 0.959, 0.969, and 0.975, respectively, with the lightest and darkest classes remaining near their feasible limits. Thus, high-performing palettes consistently occupied most of the available lightness range, regardless of the hue condition.

\textbf{(2) Contrast allocation between adjacent classes.}
Internal contrast allocation showed partial consistency. The middle interval received similar mean proportions across hues ($p_2=0.364$--$0.381$), whereas the outer intervals varied. Mean $(p_1,p_3)$ values changed from $(0.251,0.379)$ at $325^\circ$ to $(0.324,0.295)$ and $(0.315,0.320)$ at $85^\circ$ and $205^\circ$, respectively. Thus, substantial adjacent-class separation was maintained across hues, but the relatively compressed first interval observed at $325^\circ$ was less pronounced under the other conditions.

\textbf{(3) Four-class lightness profiles.}
The intermediate-class positions also differed across hues. Median normalized positions $(\tilde{L}_2,\tilde{L}_3)$ were $(0.751,0.402)$ at $325^\circ$, compared with $(0.681,0.314)$ and $(0.682,0.328)$ at $85^\circ$ and $205^\circ$, respectively. The two intermediate classes therefore shifted toward the darker end of the feasible range under the additional hues. Overall, broad lightness coverage was consistent across hues, while internal spacing and class positions remained hue-dependent.

\begin{table}[htbp]
\centering
\small

\caption{Hue-specific lightness organization of the final Top-25 palettes.}
\label{tab:hueLightness}

\renewcommand{\arraystretch}{1.2}
\setlength{\tabcolsep}{4pt}

\begin{tabular*}{\textwidth}
    {@{\extracolsep{\fill}}ccccccc@{}}
    \toprule
    \multirow{2}{*}{\textbf{Hue}}
& \multirow{2}{*}{\makecell{\textbf{Median normalized}\\
                           \textbf{\(L^*\) span}}}
    & \multicolumn{2}{c}{\textbf{Median normalized lightness}}
    & \multicolumn{3}{c}{\textbf{Mean interval proportion}} \\
    \cmidrule(lr){3-4}
    \cmidrule(l){5-7}
    & & \(\tilde{L}_2\) & \(\tilde{L}_3\)
      & \(p_1\) & \(p_2\) & \(p_3\) \\
    \midrule
    \(325^\circ\) & \(0.959\)
        & 0.751 & 0.402 & 0.251 & 0.370 & 0.379 \\
    \(85^\circ\) & \(0.969\)
        & 0.681 & 0.314 & 0.324 & 0.381 & 0.295 \\
    \(205^\circ\) & \(0.975\)
        & 0.682 & 0.328 & 0.315 & 0.364 & 0.320 \\
    \bottomrule
\end{tabular*}

\par\vspace{5pt}
\begin{minipage}{\textwidth}
    \footnotesize
    \justifying
    \noindent\textbf{Note.}
    Each set contains the 25 palettes selected by joint accuracy on the search benchmark and fixed before independent validation. Normalized lightness follows Eq. (3). Intermediate-class positions are reported as medians, and interval proportions as arithmetic means.
\end{minipage}
\end{table}

\subsubsection{Consistency across VLMs}
\label{sec:modelTransfer}

\begin{figure}[htbp]
    \centering
    \includegraphics[width=\textwidth,height=0.65\textheight,keepaspectratio]{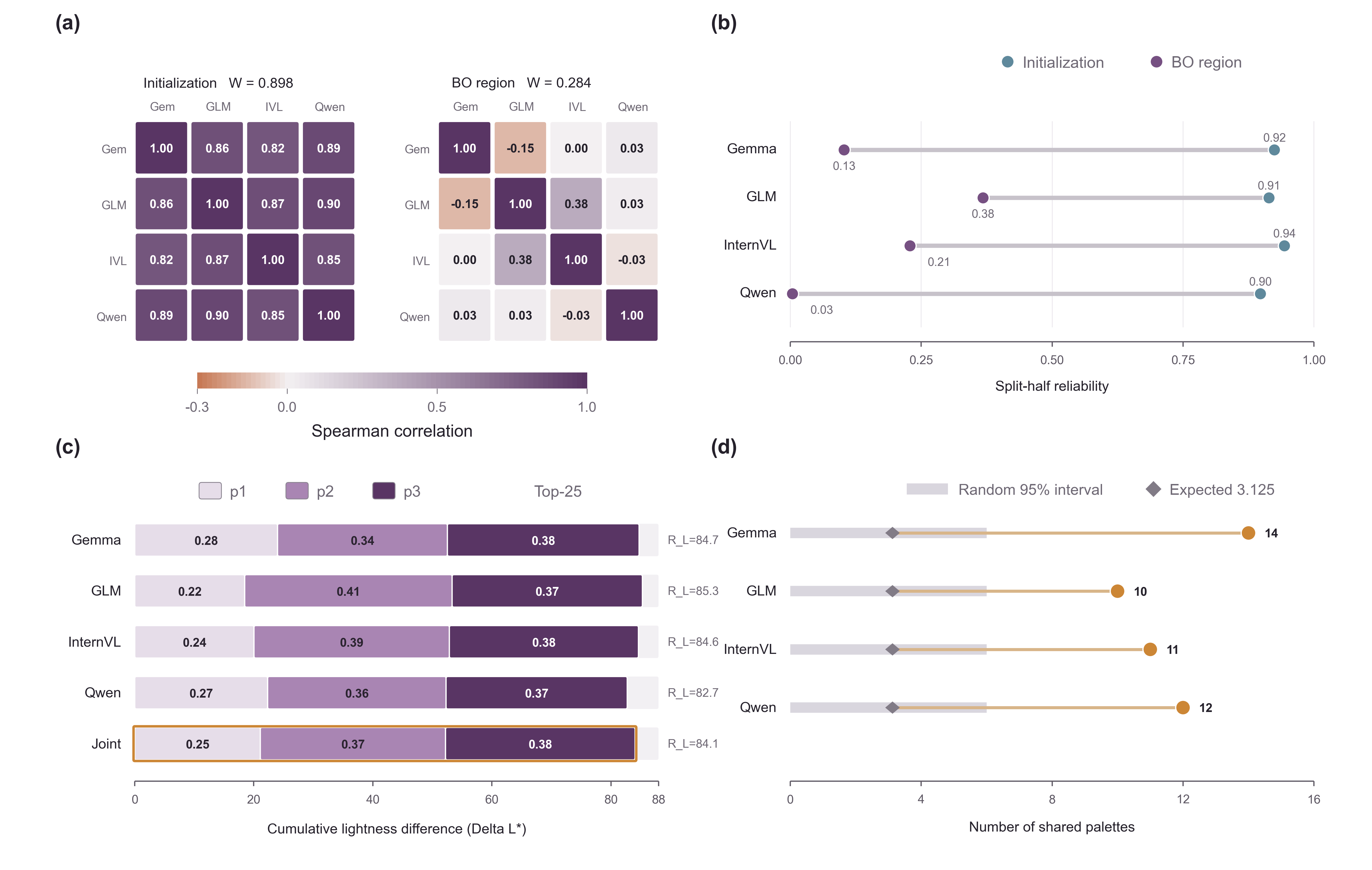}
    \caption{Cross-model consistency at $H=325^\circ$ and $C^*=20$. (a) Pairwise Spearman correlations and Kendall's coefficient of concordance ($W$) for initial and BO palettes. (b) Split-half ranking reliability across models. (c) Mean lightness span and adjacent-interval allocation within model-specific and joint Top-25 sets. Bar lengths represent mean spans, and segment shares indicate mean interval proportions. (d) Overlap between model-specific and joint Top-25 sets, compared with random-selection expectations. Model-specific sets were selected from the 200 BO candidates, whereas the final joint Top-25 set was selected from all 264 evaluated palettes.}
    \label{fig:cross_model_consistency}
\end{figure}

We further compared the model-specific Top-25 sets selected by each VLM's accuracy from the same 200 BO candidates at $(H,C^*)=(325^\circ,20)$. In addition to lightness organization, we examined agreement in individual palette selection (Figure~\ref{fig:cross_model_consistency}).

\textbf{(1) Total lightness span.}
Broad lightness coverage was also consistent across VLMs (Figure~\ref{fig:cross_model_consistency}(c)). The mean spans of the four model-specific Top-25 sets ranged from 82.74 to 85.29, occupying most of the maximum feasible span of 88. This indicates that all four VLMs favored palettes with substantial overall lightness contrast.

\textbf{(2) Contrast allocation between adjacent classes.}
The models also shared a general allocation pattern, with a relatively smaller first interval ($p_1=0.217$--$0.283$) and larger middle and final intervals. However, the middle interval varied more across models ($p_2=0.337$--$0.409$), while the final interval remained relatively stable ($p_3=0.368$--$0.380$). Thus, the models favored similar contrast organization at the reference hue, but differed in the precise allocation between adjacent classes.

\textbf{(3) Four-class lightness profiles.}
The interval differences were reflected in the relative positions of the intermediate classes. Measured within each palette's own lightness span, the mean relative positions of the second and third classes were $(1-\bar{p}_1,\bar{p}_3)$. Across models, these ranged from 0.717 to 0.783 and from 0.368 to 0.380, respectively. The third class therefore occupied a similar relative position, while the second class showed greater variation. These results indicate broadly similar relative lightness profiles across models, without requiring identical class spacing.

\textbf{(4) Agreement on individual palettes.}
Despite these structural similarities, agreement on individual palettes was weaker (Figure~\ref{fig:cross_model_consistency}(a,b,d)). Kendall's concordance decreased from $W=0.898$ for the initial palettes to $W=0.284$ for the BO palettes. Split-half ranking reliability was also low among BO candidates (0.025--0.377), indicating uncertainty in their fine-grained rankings. The model-specific Top-25 sets shared 10--14 palettes with the joint Top-25 set, compared with a random-selection expectation of 3.125. Although these overlaps were not independent because each model contributed to the joint objective, they indicate partial agreement in palette selection. Overall, consistency in lightness organization was clearer than agreement on the precise ranking of individual high-performing palettes.

Taken together, broad lightness coverage was the most consistent feature of high-performing palettes across both hues and VLMs. Substantial adjacent-class separation also recurred, while the precise contrast allocation and intermediate-class positions varied across conditions. These findings suggest that VLM-guided optimization can reveal shared principles of effective lightness encoding, while allowing palette configurations to adapt to different hues and VLMs.

\subsection{Independent comparison with human-oriented palettes}
\label{sec:humanCompare}

To examine whether palettes learned from VLM feedback could achieve reading performance comparable to established human-oriented designs, we evaluated the final joint Top-25 sets against four-class ColorBrewer Purples, YlGn, and GnBu on 100 independent validation maps (Section~\ref{sec:experSetup}). All accuracy differences are reported as the Top-25 mean minus the corresponding ColorBrewer reference.

\begin{figure}[htbp]
\centering
\includegraphics[width=\textwidth,height=0.65\textheight,keepaspectratio]{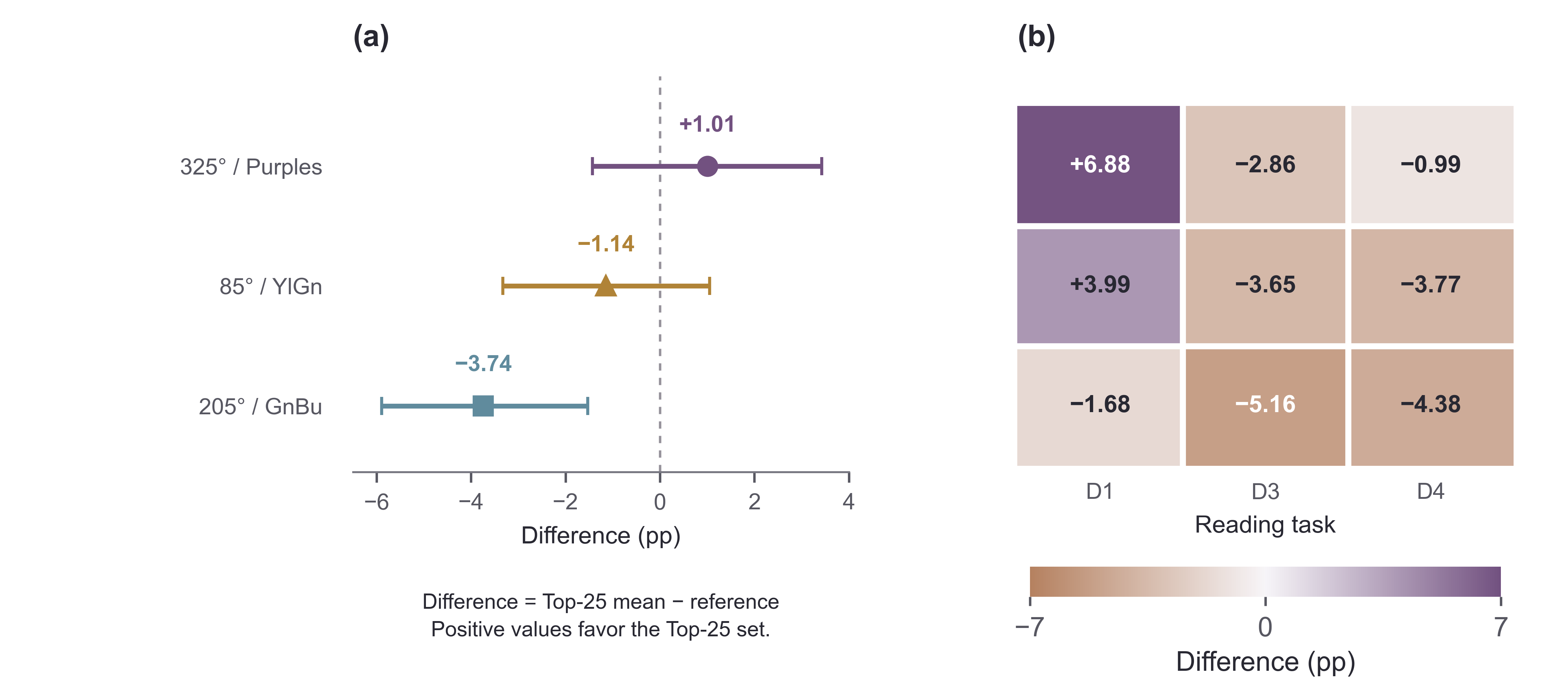}
\caption{Machine-optimized palettes versus ColorBrewer on 100 independent validation maps. Differences are calculated as the Top-25 mean minus the corresponding ColorBrewer accuracy, in pp. (a) Joint-accuracy differences with 95\% paired-bootstrap confidence intervals. (b) Task-specific differences for identification (D1), comparison (D3), and ranking (D4). Positive values favor the optimized palettes.}

\label{fig:validationComparison}
\end{figure}

\textbf{(1) Joint accuracy.}
The Top-25 sets achieved mean joint accuracies of 63.59\%, 63.19\%, and 62.18\% at $H=325^\circ$, $85^\circ$, and $205^\circ$, compared with 62.58\%, 64.33\%, and 65.92\% for Purples, YlGn, and GnBu, respectively (Figure~\ref{fig:validationComparison}(a)). The corresponding differences were $+1.01$, $-1.14$, and $-3.74$~pp, with paired-bootstrap 95\% confidence intervals of $[-1.43,3.42]$, $[-3.33,1.05]$, and $[-5.89,-1.53]$~pp. The learned palettes therefore approached the performance of Purples and YlGn, although the intervals do not establish statistical equivalence. GnBu retained a clear advantage over its corresponding learned set.

\textbf{(2) Task-specific accuracy.}
The learned palettes showed different task-level strengths from ColorBrewer (Figure~\ref{fig:validationComparison}(b)). Relative to Purples and YlGn, the Top-25 means achieved higher identification accuracy (D1) by 6.88 and 3.99~pp, respectively, but lower comparison (D3) and ranking (D4) accuracy in both cases. Against GnBu, the learned palettes performed worse across all three tasks. Thus, similar joint accuracy in the first two comparisons reflected stronger identification performance offset by weaker comparison and ranking performance.

\textbf{(3) Model-specific accuracy.}
Performance differences also depended on the VLM. Compared with Purples and YlGn, the learned palettes improved GLM accuracy by 4.80 and 3.85~pp, respectively, whereas Gemma and Qwen performed better with the ColorBrewer references in all three comparisons. InternVL showed mixed results, with nearly identical accuracy to GnBu (an absolute difference of 0.01~pp). These results indicate that comparable aggregate performance does not imply equal benefits for different machine readers.

\textbf{(4) Lightness encoding differences.}
The learned and ColorBrewer palettes also differed in their lightness organization. The learned Top-25 sets had median total lightness spans of approximately 84.4, 76.5, and 63.3 at the three hues, compared with 54.6, 50.3, and 51.3 for the corresponding ColorBrewer schemes. ColorBrewer also allocated larger proportions of its total lightness span to the final interval ($p_3=0.455$, 0.493, and 0.392) than the learned palettes ($p_3=0.379$, 0.295, and 0.320). These differences show that machine-guided palettes could approach conventional schemes in reading accuracy despite using different lightness configurations. Because the ColorBrewer references also differ in hue and chroma, this comparison describes structural differences rather than isolating their individual effects on performance.

Overall, VLM-guided palettes approached the joint reading accuracy of Purples and YlGn on independent maps, although GnBu retained an advantage. Despite differences in lightness organization and task-specific performance, these results suggest that color configurations favored by machine feedback need not follow established human-oriented designs to achieve comparable machine-reading accuracy. This highlights the value of learning cartographic color encodings directly from machine-reading feedback.

\section{Discussion}

\subsection{Task-dependent effects of learned palettes}
\label{sec:taskDependentEffects}

Although feedback-guided optimization improved joint accuracy (Section~\ref{sec:optiBehavior}), the extent to which different reading tasks benefited remained unclear. To examine these differences, we compared the initial and final Top-25 sets selected by joint accuracy from the 64 initial and all 264 evaluated palettes, respectively. Task-specific accuracy was averaged across palettes, four VLMs, and 100 search maps, with 95\% confidence intervals estimated by paired map bootstrap \citep{efron1993bootstrap}.

Across all three hue conditions, accuracy improvements followed a consistent order: attribute identification (D1) showed the largest gains (16.11--16.43~pp), followed by ranking (D4; 4.98--5.80~pp) and attribute comparison (D3; 1.45--2.72~pp) (Table~\ref{tab:taskOptimization}). The confidence intervals excluded zero for D1 and D4 across all hues, while the D3 interval included zero at $325^\circ$. Thus, all three tasks showed positive accuracy changes, although the magnitude and statistical support of these improvements differed. Despite equal task weighting in the optimization objective, the overall gains were driven primarily by identification, with smaller contributions from ranking and comparison.

These differences reflect the task-dependent effects of learned lightness encodings. Identification (D1) primarily requires matching colors to thematic classes, whereas ranking (D4) and comparison (D3) involve further judgments about attribute relationships among regions \citep{roth2013taxonomy}. VLM feedback therefore appeared particularly effective for class identification, while also improving ranking and, to a lesser extent, comparison. Although the contributions of specific lightness intervals remain unclear, these findings, together with the independent ColorBrewer comparisons in \textit{Section~\ref{sec:humanCompare}}, suggest that machine-oriented color optimization should also account for intended reading tasks rather than relying solely on joint accuracy.

\begin{table}[htbp]
\centering
\small
\caption{Task-specific accuracy changes between the initial and final Top-25 palette sets on the search benchmark.}
\label{tab:taskOptimization}

\renewcommand{\arraystretch}{1.2}
\setlength{\tabcolsep}{4pt}

\begin{tabular*}{\textwidth}
    {@{\extracolsep{\fill}}llcccc@{}}
    \toprule
    \textbf{Hue}
    & \textbf{Task}
    & \shortstack{\textbf{Initial Top-25}\\
                   \textbf{accuracy (\%)}}
    & \shortstack{\textbf{Final Top-25}\\
                   \textbf{accuracy (\%)}}
    & \shortstack{\textbf{Difference}\\
                   \textbf{(pp)}}
    & \shortstack{\textbf{95\% CI}\\
                   \textbf{(pp)}} \\
    \midrule
    $325^\circ$
        & D1: Identification & 72.07 & 88.50 & 16.43 & $[13.86,19.02]$ \\
        & D3: Comparison     & 49.49 & 50.94 & 1.45 & $[-0.22,3.04]$ \\
        & D4: Ranking        & 57.27 & 63.07 & 5.80 & $[3.21,8.44]$ \\
        & Joint              & 59.61 & 67.50 & 7.89 & $[6.46,9.34]$ \\
    \midrule
    $85^\circ$
        & D1: Identification & 71.86 & 88.20 & 16.34 & $[13.95,18.74]$ \\
        & D3: Comparison     & 49.42 & 52.14 & 2.72 & $[1.18,4.32]$ \\
        & D4: Ranking        & 58.24 & 63.22 & 4.98 & $[2.25,7.71]$ \\
        & Joint              & 59.84 & 67.85 & 8.01 & $[6.72,9.31]$ \\
    \midrule
    $205^\circ$
        & D1: Identification & 68.53 & 84.64 & 16.11 & $[13.65,18.56]$ \\
        & D3: Comparison     & 49.98 & 51.55 & 1.57 & $[0.03,3.12]$ \\
        & D4: Ranking        & 57.93 & 63.48 & 5.55 & $[3.00,8.10]$ \\
        & Joint              & 58.81 & 66.56 & 7.74 & $[6.32,9.18]$ \\
    \bottomrule
\end{tabular*}

\par\vspace{5pt}
\begin{minipage}{\textwidth}
    \footnotesize
    \justifying
    \noindent\textbf{Note.}
    Initial Top-25 palettes were selected from 64 initial candidates, whereas final Top-25 palettes were selected from all 264 evaluated candidates; the two sets may overlap. Differences are final minus initial accuracy. Confidence intervals were obtained by paired map bootstrap with fixed palette membership and do not account for selection uncertainty.
\end{minipage}
\end{table}

\subsection{Machine-learned versus human-oriented color encodings}
\label{sec:machineHumanComparison}

The comparison in \textit{Section~\ref{sec:humanCompare}} suggests that effective machine-reading performance does not necessarily require the same lightness configurations as established human-oriented palettes (ColorBrewer palettes). Traditional cartographic color design has been guided by principles of human visual perception and discrimination, as reflected in ColorBrewer \parencite{brewer2003colorbrewer,harrower2003colorbrewer}. However, the learned palettes approached the reading accuracy of two ColorBrewer references despite differences in their lightness organization. This suggests that effective color encoding for machine readers is not limited to predefined human-oriented configurations, and that alternative lightness arrangements can achieve similar reading performance. Importantly, this does not establish that humans and machines have different perceptual preferences, but rather reveals additional possibilities for machine-oriented color design.

These findings suggest a complementary role for machine feedback in cartographic design. Established principles, such as sequential lightness ordering and sufficient class separation, remain valuable for constraining the design space \parencite{brewer2003colorbrewer,sun2026toward}. However, the specific allocation of lightness contrast need not be prescribed solely by conventional schemes. Instead, it can be refined according to the reading performance of the intended models and tasks, whose requirements may differ \parencite{liu2018somewhere,sun2026toward}. Machine feedback therefore offers a means of extending human-oriented cartographic knowledge through empirical design exploration, rather than replacing it. Because the compared schemes also differed in hue and chroma, further controlled comparisons are needed to isolate the effects of their lightness configurations.

\subsection{Limitations and future work}

This study showed that VLM feedback can guide sequential palette
search and identify lightness patterns associated with high reading
accuracy, but several limitations remain.

First, to keep repeated VLM evaluations computationally manageable
and isolate lightness organization, we optimized four lightness
values while holding hue and chroma fixed within each search.
In practice, sequential palettes can vary along all three color
dimensions and contain different numbers of classes. The findings
therefore apply to the tested design space. Future work could
extend the search to joint lightness, chroma, and hue variation
and examine whether the observed patterns persist with additional
classes.

Second, the benchmark used fixed map content, balanced tasks, and
a standardized layout to make palette comparisons interpretable.
Although independent validation introduced new geographic regions,
it retained the same task and rendering procedures. Practical maps
vary in polygon size, labeling density, background, and display
resolution, which may alter the usefulness of particular color
differences. Testing the selected palettes across these conditions
would help establish where the design findings remain applicable.

Third, the joint objective combined feedback from four VLMs,
providing a broader evaluation basis than a single reader but
remaining specific to the participating models. Evaluation with
held-out models would test whether the learned configurations
support readers outside the optimization process. For maps intended for both people and machines, matched human evaluations would also be needed to assess their suitability for shared use.

\section{Conclusion}

This study moves beyond evaluating predefined cartographic color schemes by investigating whether VLMs can guide color design through their own map-reading feedback. By integrating controlled map-reading evaluation with Bayesian optimization, we demonstrate that machine feedback can effectively guide the discovery and refinement of sequential choropleth palettes. The resulting designs exhibit recurring lightness characteristics, showing that VLM reading outcomes can serve not only as an evaluation measure but also as a source of feedback for cartographic design. More importantly, the learned palettes approached the reading accuracy of two established ColorBrewer schemes despite differences in their lightness configurations. These findings suggest that effective color encodings for machine readers need not reproduce established human-oriented configurations. Rather than replacing conventional cartographic principles, machine-reading feedback provides an additional basis for exploring and refining color designs according to the needs of intended machine readers. This extends cartographic color design beyond the selection of predefined schemes toward the discovery of alternative encodings informed by their actual reading performance.

However, these findings remain limited to four-class sequential palettes, controlled map-reading conditions, and the evaluated VLMs. Future research should examine more flexible color configurations, diverse map contexts, and unseen models. Incorporating human evaluations alongside machine feedback would further clarify how learned color encodings could support both human and machine readers.

\section*{Funding details}
\noindent This work was supported by the National Natural Science Foundation of China (grant nos. 42501551 and 42371455) and The Natural Science Foundation of Hunan Province (grant no. 2026JJ50442).

\section*{Generative AI Use Disclosure Statement}
During the preparation of this manuscript, the authors used ChatGPT (OpenAI) to assist with language editing and improving readability. All AI-assisted content was carefully reviewed and revised by the authors, who take full responsibility for the final manuscript.

\section*{Disclosure statement}
\noindent No potential conflict of interest was reported by the author(s).

\section*{Data availability statement}
The data and software that support the findings of this study are available in Figshare at \mbox{\url{https://doi.org/10.6084/m9.figshare.34441197}} under the Creative Commons Attribution 4.0 International (CC BY 4.0) license \citep{Zhou2026}.

\Needspace{12\baselineskip}
\section*{CRediT authorship contribution statement}
\noindent\textbf{Chengyun Zhou:} Methodology, Data curation, Software, Validation, Visualization, Writing - Original draft.
\textbf{Yonghe Sun:} Methodology, Data curation, Software, Writing - Original draft.
\textbf{Hua Liao:} Writing - Review \& Editing, Supervision, Project administration, Funding Acquisition.
\textbf{Wenjia Xu:} Writing - Review \& Editing, Supervision.
\textbf{Kaichun Zhou:} Writing - Review \& Editing, Supervision.
\textbf{Mengjie Zhou:} Writing - Review \& Editing, Funding Acquisition.
\textbf{Weihua Dong:} Writing - Review \& Editing, Supervision.
\textbf{Zhiwei Wei:} Conceptualization, Methodology, Investigation, Writing - Original draft, Supervision, Project administration, Funding Acquisition.

\printbibliography[title={References}]
\end{document}